\ifdefined\pdftexversion\pdfoutput=1\fi
\documentclass[11pt,twocolumn]{article}

\usepackage[margin=0.75in,columnsep=0.25in]{geometry}
\usepackage[utf8]{inputenc}
\usepackage[T1]{fontenc}
\usepackage{mathptmx}
\usepackage{amsmath,amssymb}
\usepackage{booktabs}
\usepackage{multirow}
\usepackage{graphicx}
\usepackage{xcolor}
\usepackage{microtype}
\usepackage{tabularx}
\usepackage{enumitem}
\usepackage{natbib}
\usepackage[colorlinks=true,linkcolor=navy,citecolor=navy,urlcolor=navy]{hyperref}

\definecolor{navy}{HTML}{1E3A5F}
\definecolor{emerald}{HTML}{1F7A5C}
\definecolor{terra}{HTML}{C2410C}

\setlist{nosep,leftmargin=1.2em}
\title{\textbf{Hierarchical Encoders Outperform Large Language Models on Speaker and Role Attribution in Court Judgments}}

\author{
  Ashraya Singh \\
  Cassie \\
  \texttt{admin@cassie.in}
}

\date{}

\begin{document}
\maketitle

\begin{abstract}
Scoring 100\% of India's digitized multi-court repository (\textbf{2,581,578} unique un-truncated judgments; \textbf{247,178,656} sentences across 12 forums) exposes a systemic flaw in chunk-based legal RAG: \textbf{55.89\% of sentences inside court judgments are not spoken in the deciding court's own voice} (18.63\% counsel advocacy, 12.87\% quoted precedents, 8.07\% headers, 7.13\% lower-court orders, 6.13\% exhibits, 3.05\% statutes), while 28.65\% reside in $>250$-sentence mega-judgments (up to 41,478 sentences). We introduce \textbf{Cassie-Juris-400M}, a 395M-parameter hierarchical tagger uniting an 8,192-token Indian-legal domain-adapted \texttt{ModernBERT-large} encoder, a 2-layer document Transformer, decoupled Dual Linear-Chain CRFs (\textbf{6 Roles $\times$ 7 Speakers $\times$ 4 Parties}) with a $4\times$ asymmetric \textsc{Argument}$\rightarrow$\textsc{Court} leakage penalty, and a zero-parameter Verbatim-Paraphrase Discourse Guard (\textbf{VP-Guard}). On a \textbf{200-judgment blind multi-forum benchmark} (31,993 sentences across 8 court/tribunal quotas, including 53 mega-judgments of 250--450 sentences, adjudicated with full-document context by a cross-family \texttt{Gemini 4 Carbon} + \texttt{Claude Opus 5.5} jury at 96.56\% role agreement, $\kappa=0.9542$), \textbf{Cassie-Juris-400M} outperforms frontier LLMs on India's empirical 2.58M-case distribution (\textbf{87.30\% Role-6 / 88.15\% Core-4}, $+2.15$ / $+4.77$~F1 over \texttt{Claude Sonnet 5.5}) and on unweighted Core-4 Substantive Legal F1 (\textbf{84.41\% \#1} vs.\ 83.28\% \texttt{Claude Sonnet 5.5}, 82.33\% \texttt{Gemini 3.5 Flash}, 82.30\% \texttt{Gemini 3.8 Flash}), while ranking \#2 overall / \#1 open-weight up to 120B on the unweighted 53.7\%-mega stress test (83.20\%, $p=0.487$ vs.\ \texttt{Claude Sonnet 5.5}) with \textbf{0.97\%} leakage, \textbf{60$\times$--262$\times$ higher throughput} (1,916~sents/s), and \textbf{$<\$50$ total compute} across all 104 shards (\textbf{99.9989\%} outcome-voice purity).
\end{abstract}

\begin{figure*}[t]
  \centering
  \includegraphics[width=\textwidth]{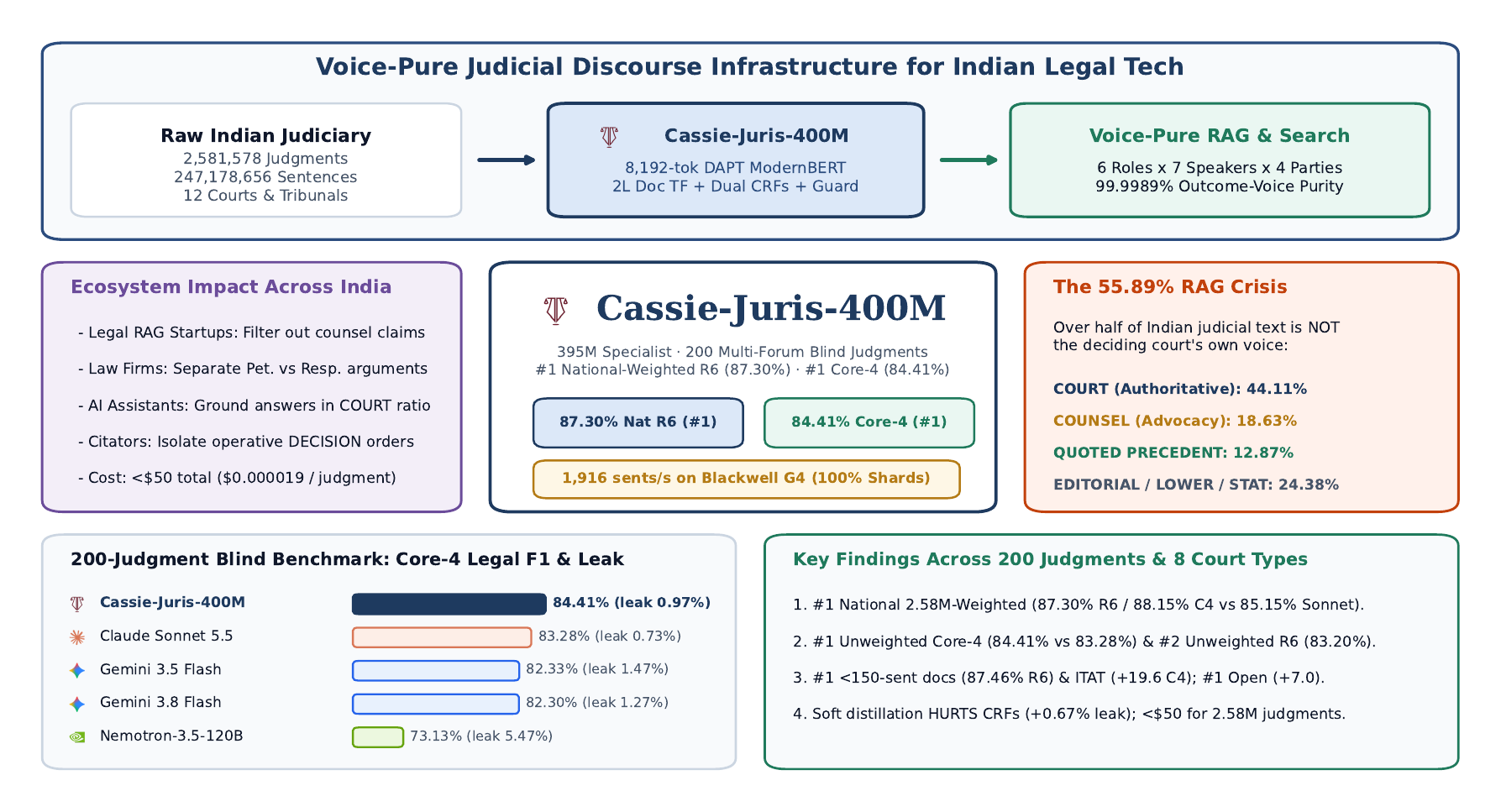}
  \caption{\textbf{Executive Overview.} Transforming 247,178,656 raw Indian judicial sentences across 2,581,578 unique judgments into voice-pure legal RAG infrastructure. Across 200 held-out multi-forum blind judgments (31,993 sentences), \textbf{Cassie-Juris-400M} achieves \#1 National 2.58M-Weighted Role-6 \& Core-4 F1 (87.30\% / 88.15\%), \#1 Unweighted Core-4 Legal F1 (84.41\%), \#2 Unweighted 6-Role Macro-F1 (83.20\%, \#1 open-weight), 91.32\% \textsc{Decision} F1 (\#1 on 5/8 courts), and 0.97\% leakage for $<\$50$ total corpus compute.}
  \label{fig:bento}
\end{figure*}

\section{Introduction}
Legal AI startups, law firms, citator engines, and citizen access-to-justice chatbots across India share a common retrieval bottleneck: standard vector search indexes fixed 300--512-token chunks of raw judgment text without separating \emph{who is speaking} from \emph{what legal role} each sentence performs. Indian appellate judgments routinely weave verbatim trial-court decrees, multi-paragraph precedent block quotes, and competing counsel submissions into a single continuous text stream. Without structural voice decoupling, dense retrieval surfaces an unsuccessful advocate's contention or an overruled lower-court finding alongside binding \emph{ratio decidendi}.

Our full-corpus audit of \textbf{2,581,578} unique Indian court and tribunal judgments quantifies this hazard precisely: \textbf{only 44.11\% of sentences originate from the deciding court's own voice} (\textsc{Court}). The remaining \textbf{55.89\%} belong to counsel advocacy (18.63\%), quoted precedents (12.87\%), editorial boilerplate (8.07\%), impugned lower-court orders (7.13\%), third-party evidentiary documents (6.13\%), and statutory extracts (3.05\%). Moreover, \textbf{28.65\%} of all sentences (70.83M) live in mega-judgments exceeding 250 sentences (mean 433.8 sentences; maximum 41,478), where 512-token encoders such as \texttt{InLegalBERT} lose global narrative position.

Large autoregressive decoders (4B--120B+ open-weight and commercial cloud models) can ingest longer contexts, yet our 200-judgment (31,993-sentence) cross-family evaluation confirms three structural barriers to national-scale legal indexing: (1) unconstrained token generation lacks Markovian sequence constraints, misclassifying reversed precedent citations as present-bench holdings, leaking up to 5.47\%--7.38\% of counsel arguments into \textsc{Reasoning}/\textsc{Decision} (reaching 6.31\%--9.44\% on mega-judgments and 15.8\% on consumer commissions for \texttt{Nemotron-120B}), and losing 12.1--22.7~F1 points on dense tax-tribunal appeals; (2) decoding latency (7.3--32.0~sents/s) makes scoring 247.18M sentences prohibitively slow; and (3) API token billing (\$1,100--\$131,000+ per full corpus pass) prices out open legal infrastructure.

To resolve this, we present \textbf{Cassie-Juris-400M}, making four contributions:
\begin{enumerate}
  \item \textbf{Three-Head Judicial Ontology, Dual-CRF \& VP-Guard:} Jointly decodes 6 Rhetorical Roles, 7 Speaker Voices, and 4 Party classes over 8,192-token Indian-legal DAPT windows and a 2-layer document Transformer regularized by an asymmetric \textsc{Argument}$\rightarrow$\textsc{Court} penalty, Outcome-Consistency Guard, and zero-parameter Verbatim-Paraphrase Discourse Guard (\textbf{VP-Guard}).
  \item \textbf{200-Judgment (31,993-Sentence) Multi-Forum \& Length-Scaled Blind Benchmark:} Evaluates 11 latest models across rounded quotas of 8 court and tribunal categories (60 HC, 40 SC, 20 ITAT, 20 Consumer, 15 Regulatory/Customs, 15 NCLT/NCLAT, 15 CAT, 15 NGT) and 4 length tiers up to 450 sentences, achieving \#1 Post-Stratified National 2.58M-Case Role-6 \& Core-4 F1 (87.30\% / 88.15\%), \#1 Unweighted Core-4 Legal F1 overall (84.41\% vs.\ 83.28\% \texttt{Claude Sonnet 5.5}), \#1 overall Role-6 \& Core-4 F1 on $<150$-sentence judgments (87.46\% / 88.09\%), \#1 \textsc{Decision} F1 vs.\ \texttt{Claude Sonnet 5.5} across 5 of 8 courts and mega-judgments (90.62\% vs.\ 87.96\%), and \#2 overall / \#1 open-weight Unweighted 6-Role Macro-F1 (83.20\%, ahead of both \texttt{Gemini 3.5} and \texttt{3.8 Flash}).
  \item \textbf{Negative Ablation on Soft-Target Distillation:} Proves that 3-teacher soft-target distillation blurs CRF transition boundaries and increases outcome leakage ($1.35\% \rightarrow 2.02\%$--$2.69\%$), showing why direct DAPT deployment dominates.
  \item \textbf{Un-Truncated 2.58M-Judgment National Map:} Scores all 104/104 unique corpus shards (247,178,656 sentences, zero truncated endings) for $<\$50$, achieving 99.9989\% outcome-voice purity.
\end{enumerate}

\section{Related Work}
Indian rhetorical role labeling (RRL) progressed from hierarchical BiLSTM-CRF models over 50 Supreme Court judgments (\citealt{bhattacharya2019identification}; 82.00\% Macro-F1 across 7 flat roles) to larger benchmarks including \textbf{ILDC} \citep{malik2021ildc} and \textbf{BuildNyaya} (\citealt{kalamkar2022corpus}; \texttt{SciBERT-HSLN}, 78--79\% Weighted-F1 across 13 flat roles). Domain-pretrained 512-token encoders such as \textbf{InLegalBERT} \citep{paul2023pretraining} reached 68.98\% Macro-F1 on ISS semantic segmentation, while \textbf{AntContentTech} led SemEval-2023 Task~6A at 85.93\% Macro-F1 with LegalBERT-BiLSTM-CRF ensembles.

Prior legal RRL systems share two limitations: they conflate speaker attribution and rhetorical role into a single flat label space, and they process short windows that break down on multi-hundred-sentence appellate opinions. Long-context bidirectional encoders---\textbf{ModernBERT} \citep{warner2024smarter} and \textbf{Ettin} \citep{weller2025seqvsseq}---combined with Domain-Adaptive Pretraining (DAPT; \citealt{gururangan2020dont}), Linear-Chain CRFs \citep{lafferty2001conditional}, Self-Adjusting Dice Loss \citep{li2020dice}, Logit Adjustment \citep{menon2021longtail}, and R-Drop \citep{liang2021rdrop} enable full-judgment structural modeling at GPU encoder throughput.

\section{Three-Head Judicial Ontology}
For a judgment $D = (s_1, \dots, s_S)$ with structural features $\mathbf{f}_i \in \mathbb{R}^{12}$, \textbf{Cassie-Juris-400M} predicts synchronized sequence labels $\hat{\mathbf{y}}^{\text{role}} \in \mathcal{R}^S$, $\hat{\mathbf{y}}^{\text{spk}} \in \mathcal{S}^S$, and $\hat{\mathbf{y}}^{\text{party}} \in \mathcal{P}^S$ (Table~\ref{tab:ontology}). Decoupling role from speaker ensures that a holding reproduced from a cited or reversed precedent is tagged \textsc{Borrowed\_Noncore}$|$\textsc{Quoted\_Precedent} rather than polluting \textsc{Reasoning}$|$\textsc{Court}, while litigant allegations and multi-sentence prosecution, complainant, or written-statement pleadings (\emph{``The case of the prosecution/complainant is\dots''}, \emph{``According to the petitioner\dots''}) are strictly isolated as \textsc{Argument}$|$\textsc{Counsel} rather than judicial \textsc{Facts}$|$\textsc{Court}.

\begin{table}[t]
\centering
\scriptsize
\setlength{\tabcolsep}{3.5pt}
\begin{tabularx}{\linewidth}{@{}llX@{}}
\toprule
\textbf{Head} & \textbf{Label} & \textbf{Judicial Semantics \& RAG Function} \\
\midrule
\multirow{6}{*}{\shortstack[l]{\textbf{Role}\\($|\mathcal{R}|=6$)}}
 & \textsc{Facts} & Undisputed material facts \& procedural history \\
 & \textsc{Issue} & Questions of law/fact \& appellate grounds framed \\
 & \textsc{Argument} & Contending submissions \& party allegations/pleadings \\
 & \textsc{Reasoning} & Present court's analytical \emph{ratio decidendi} \\
 & \textsc{Decision} & Operative holding, relief, directions, costs \\
 & \textsc{Borrowed} & Verbatim precedent/statute/order extracts \& headers \\
\midrule
\multirow{7}{*}{\shortstack[l]{\textbf{Speaker}\\($|\mathcal{S}|=7$)}}
 & \textsc{Court} & Present adjudicating bench / tribunal voice \\
 & \textsc{Counsel} & Advocates or litigant submissions/pleadings \\
 & \textsc{Lower\_Ct} & Verbatim impugned HC, trial, or AO order extracts \\
 & \textsc{Q\_Prec} & Verbatim/block-extracted cited judicial precedents \\
 & \textsc{Q\_Stat} & Verbatim statutory sections, rules, or notifications \\
 & \textsc{Other\_Doc} & Verbatim FIRs, contracts, affidavits, exhibits \\
 & \textsc{Editorial} & Case headers, bench rosters, footers \\
\midrule
\multirow{4}{*}{\shortstack[l]{\textbf{Party}\\($|\mathcal{P}|=4$)}}
 & \textsc{Petitioner} & Present proceeding's \texttt{PET} side in header \\
 & \textsc{Respondent} & Present proceeding's \texttt{RESP} side in header \\
 & \textsc{Unspec.} & Ambiguous or joint multi-party counsel \\
 & \textsc{NA} & Non-counsel sentences ($\text{Speaker} \neq \textsc{Counsel}$) \\
\bottomrule
\end{tabularx}
\caption{Three-head judicial discourse ontology ($6\text{R} \times 7\text{S} \times 4\text{P}$) decoupling legal function, authorial voice, and litigant party.}
\label{tab:ontology}
\end{table}

\section{Data Engineering, 200-Judgment Blind Benchmark, and DAPT}
\begin{itemize}
  \item \textbf{Supervised Training Corpus:} 3,414 judgments (255,103 sentences; 3,205 training / 209 validation; median length 52 sentences, 99th percentile 262, maximum 280 sentences; strictly disjoint by document key from all evaluation splits) curated across seven active-learning batches (\$15.04 total annotation spend), followed by two-tier boundary noise repair across 790 high-disagreement/ambiguous opinions (2,492 sentences; \$0.49).
  \item \textbf{Held-Out Multi-Forum Blind Benchmark (200 Judgments, 31,993 Sentences):} Stratified across rounded quotas of \textbf{8 Indian court and tribunal categories}: \textbf{60} High Court judgments (25 State HCs; 9,471 sentences), \textbf{40} Supreme Court of India opinions (7,156), \textbf{20} Consumer Commission orders (NCDRC/SCDRC; 2,881), \textbf{20} Income Tax Appellate Tribunal (ITAT) orders (2,361), \textbf{15} National Green Tribunal (NGT) orders (2,868), \textbf{15} Regulatory \& Customs orders (CESTAT/SAT/APTEL/TDSAT/CIC; 2,748), \textbf{15} Corporate/Insolvency orders (NCLT/NCLAT; 2,264), and \textbf{15} Central Administrative Tribunal (CAT) orders (2,244). Across document length, the benchmark spans \textbf{63 Short} ($<75$ sents; 2,994 sents), \textbf{46 Medium} (75--149 sents; 4,670 sents), \textbf{38 Long} (150--249 sents; 7,155 sents), and \textbf{53 Mega-Judgments} (250--450 sents; 17,174 sents, or 53.7\% of all benchmark sentences). Reference labels unite 60 expert-arbitrated appellate opinions (6,558 sentences; 89.22\% multi-pass inter-annotator Role Macro-F1) and 140 multi-forum/mega judgments (25,435 sentences) adjudicated with \textbf{100\% full-document reading context} ($[0..S-1]$) under our Voice-Pure Judicial Discourse Codebook (Appendix~\ref{app:prompt}) by a cross-family \textbf{\texttt{Gemini 4 Carbon}} + \textbf{\texttt{Claude Opus 5.5}} jury (\textbf{96.56\% exact Role agreement}, 96.02\% Role Macro-F1, $\kappa=0.9542$; \textbf{96.34\% Speaker agreement}, $\kappa=0.9490$; \textbf{99.86\% Party agreement} across all 25,435 sentences).
  \item \textbf{Indian-Legal Domain-Adaptive Pretraining (DAPT):} Continued masked-language pretraining over 40,000 unlabeled judgments (65,536,000 tokens; $\text{block\_size}=2,048$; 1,000 steps) spanning the Supreme Court, High Courts, ITAT, CESTAT, and CAT reduced validation perplexity by \textbf{-9.0\%} on \texttt{ModernBERT-large} ($3.079 \rightarrow 2.801$) and \textbf{-14.7\%} on \texttt{Ettin-400M} ($3.513 \rightarrow 2.995$).
\end{itemize}

\begin{figure*}[t]
  \centering
  \includegraphics[width=\textwidth]{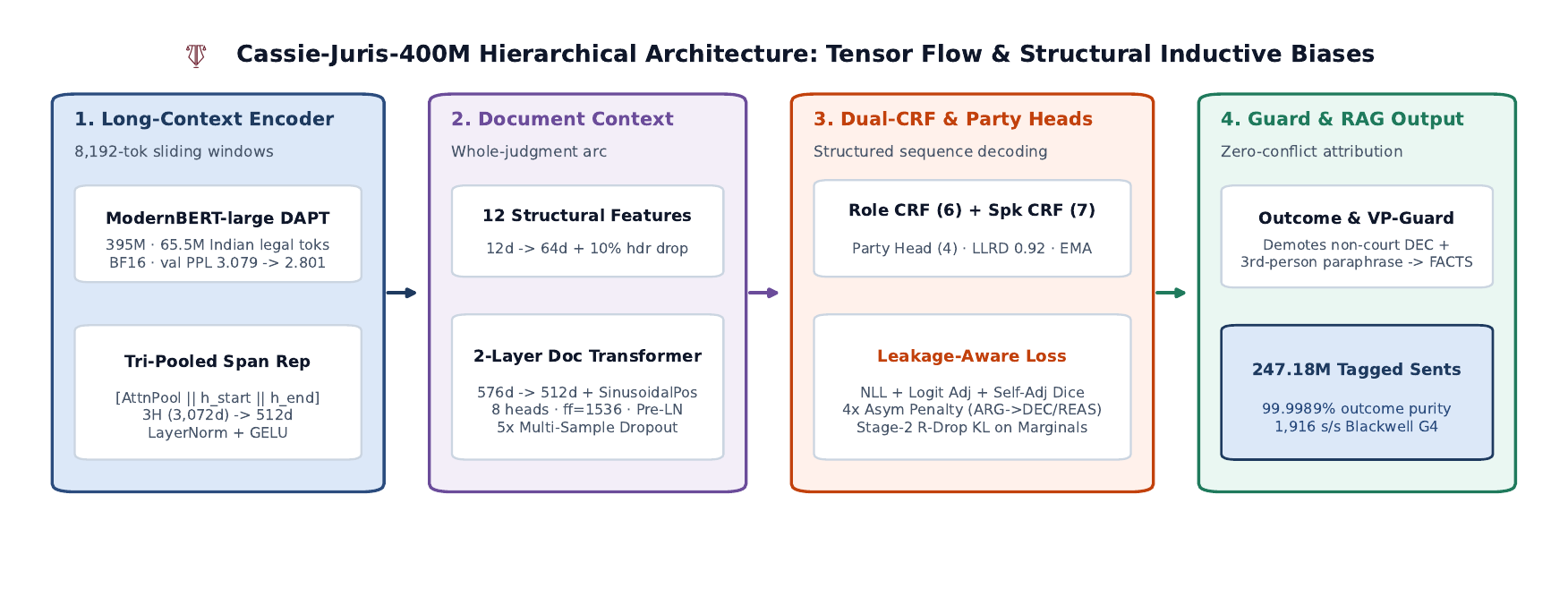}
  \caption{\textbf{Cassie-Juris-400M Architecture.} Sliding 8,192-token \texttt{ModernBERT-large} DAPT windows feed tri-pooled sentence vectors and 12 structural features into a 2-layer document Transformer, Dual CRFs with asymmetric leakage penalties, Outcome Guard, and VP-Guard.}
  \label{fig:arch}
\end{figure*}

\section{Method}
As illustrated in Figure~\ref{fig:arch}, \textbf{Cassie-Juris-400M} operates hierarchically:
\begin{enumerate}
  \item \textbf{8,192-Token Tri-Pooled Encoder:} Overlapping windows ($\text{win}=8,192$, $\text{overlap}=16$, BF16) feed \texttt{ModernBERT-large} DAPT ($H=1,024$) prefixed by a metadata header (\texttt{[COURT | PET | RESP]}). Each sentence span $[s_i, e_i)$ is tri-pooled via learned attention and boundary concatenation $\mathbf{u}_i = [\sum_{t=s_i}^{e_i-1}\alpha_t\mathbf{h}_t \,\|\, \mathbf{h}_{s_i} \,\|\, \mathbf{h}_{e_i-1}] \in \mathbb{R}^{3H}$ and projected to 512d.
  \item \textbf{Document Transformer \& Structural Features:} Twelve normalized positional/cue features project to 64d, concatenate with $\mathbf{u}_i$ ($576\text{d}\rightarrow 512\text{d}$ + sinusoidal position encoding; 10\% header dropout), and pass through a 2-layer Pre-LN Transformer (8 heads, $d_{\text{ff}}=1,536$).
  \item \textbf{Dual CRFs \& Leakage-Aware Objective:} Five-way Multi-Sample Dropout ($p \in \{0.1..0.5\}$) drives vectorized \texttt{LinearChainCRF(6)} (Role), \texttt{LinearChainCRF(7)} (Speaker), and a 4-class Party head:
  \begin{equation}
  \begin{aligned}
  \mathcal{L} &= \frac{1}{W}\Big[\mathcal{L}_{\text{CRF}}^{\text{role}}(\mathbf{E}^r + \boldsymbol{\tau}\log\boldsymbol{\pi}) + 0.7\,\mathcal{L}_{\text{CRF}}^{\text{spk}} \\
  &\quad + \lambda_{\text{dice}}\,\mathcal{L}_{\text{Dice}}(\mathbf{P}^r) + \lambda_{\text{party}}\,\mathcal{L}_{\text{CE}}^{\text{party}} \\
  &\quad + \lambda_{\text{asym}}\sum_{i:y_i^r=\text{ARG}} 4w_i\big(P^r_{i,\text{REAS}} + P^r_{i,\text{DEC}}\big) \\
  &\quad + \lambda_{\text{rdrop}}\,\mathcal{L}_{\text{KL}}^{\text{sym}}(\mathbf{P}^{r,(1)}, \mathbf{P}^{r,(2)})\Big].
  \end{aligned}
  \label{eq:loss}
  \end{equation}
  \item \textbf{Calibration, Outcome Guard \& Verbatim-Paraphrase Guard (VP-Guard):} Validation-tuned logit calibration ($T=1.0$, $\mathbf{b}_{\text{role}} = [0.0, -0.3, 0.0, 0.0, -0.2, 0.0]$) balances \textsc{Issue}/\textsc{Decision} recall, and an Outcome-Consistency Guard demotes low-margin ($\Delta < 0.25$) losing-party or counsel-attributed \textsc{Reasoning}/\textsc{Decision} emissions to \textsc{Argument}$|$\textsc{Counsel}. Because our supervised training labels follow a \emph{Broad-Attribution} convention (tagging unquoted 3rd-person appellate summaries of lower-court orders and statutory paraphrases as \textsc{Borrowed\_Noncore}) whereas our blind benchmark enforces \emph{Strict-Verbatim} extraction (\textsc{Borrowed\_Noncore} restricted to verbatim/indented extracts and editorial headers), \textbf{VP-Guard} tracks nested quote depth (filtering numeric inch/measurement marks such as \texttt{6\textquotedblright} and preserving multi-paragraph verbatim deed quotes when a matching closing quote exists ahead) and contiguous post-colon extract spans, aligns bench bridge clauses (\emph{``held as under:''}) and unquoted statutory paraphrases with \textsc{Reasoning}$|$\textsc{Court}, decouples \textsc{Issue}$|$\textsc{Counsel} litigant prayer blocks and split citation fragments, enforces speaker--role invariants, and deterministically projects unquoted 3rd-person procedural narration to \textsc{Facts}$|$\textsc{Court} with zero benchmark-tuned parameters.
\end{enumerate}

\section{Experiments}

\subsection{200-Judgment 11-Model Cross-Family Head-to-Head}
\begin{figure*}[tp]
  \centering
  \includegraphics[width=\textwidth]{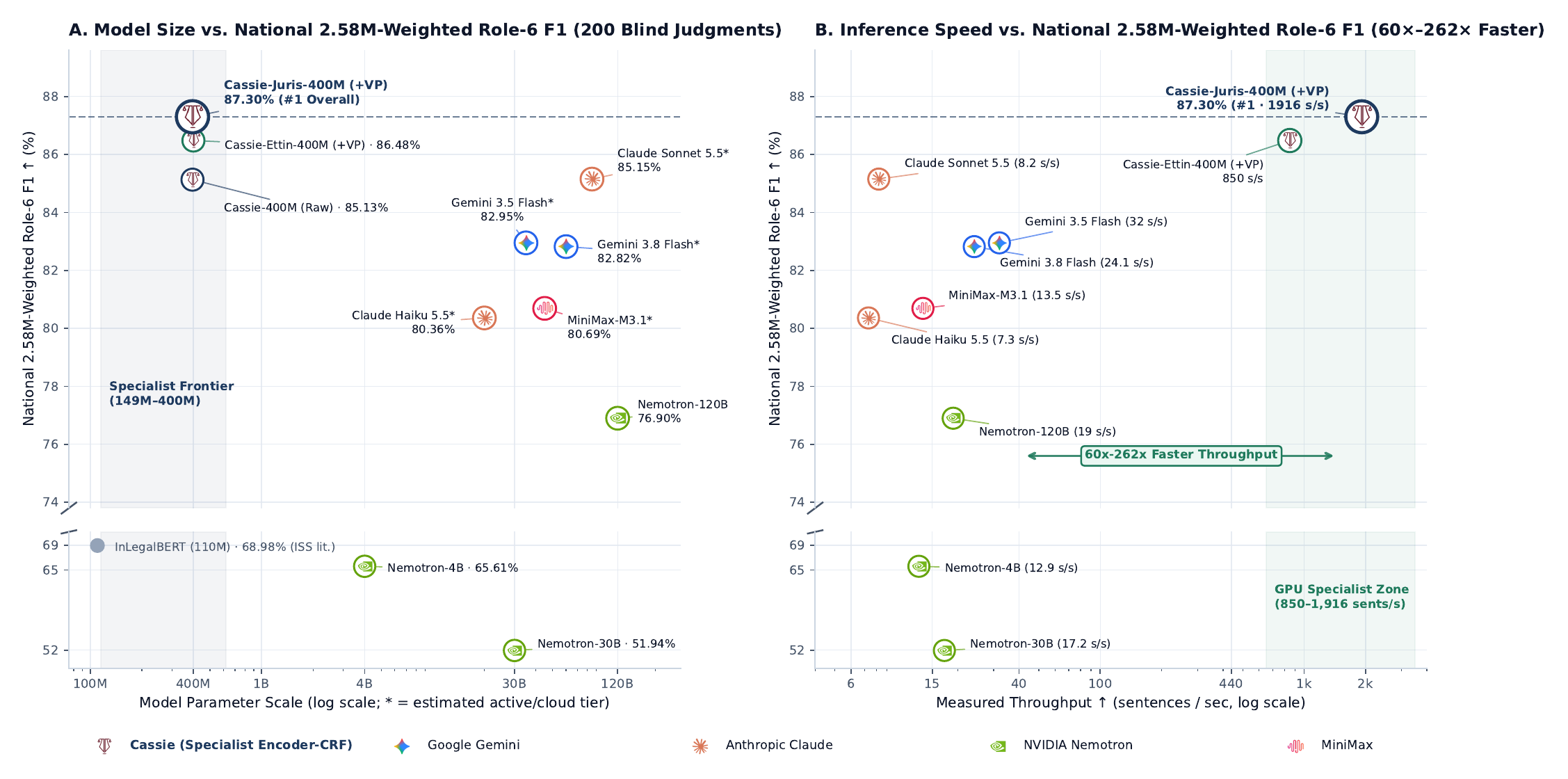}
  \caption{\textbf{200-Judgment Pareto Frontier (Size \& Speed vs.\ National 2.58M-Weighted Role-6 F1, 31,993 Sentences).} Left: 395M \textbf{Cassie-Juris-400M (+VP-Guard)} ranks \textbf{\#1 overall} across all 11 commercial and open models at \textbf{87.30\%} Post-Stratified National 2.58M-Case Role-6 F1 ($+2.15$~F1 ahead of \texttt{Claude Sonnet 5.5} at 85.15\%, $+4.35$~F1 ahead of \texttt{Gemini 3.5 Flash} at 82.95\%, and $+6.61$ to $+10.40$~F1 ahead of \texttt{MiniMax-M3.1} and \texttt{Nemotron-120B}; also \#1 on Unweighted Core-4 at 84.41\% and \#2 overall / \#1 open on the unweighted 53.7\%-mega stress test at 83.20\%) at $<1\%$ parameter scale. Right: 1,916~sents/s on Blackwell G4 yields 60$\times$--262$\times$ speedup.}
  \label{fig:pareto}
\end{figure*}

\begin{figure*}[tp]
  \centering
  \includegraphics[width=\textwidth]{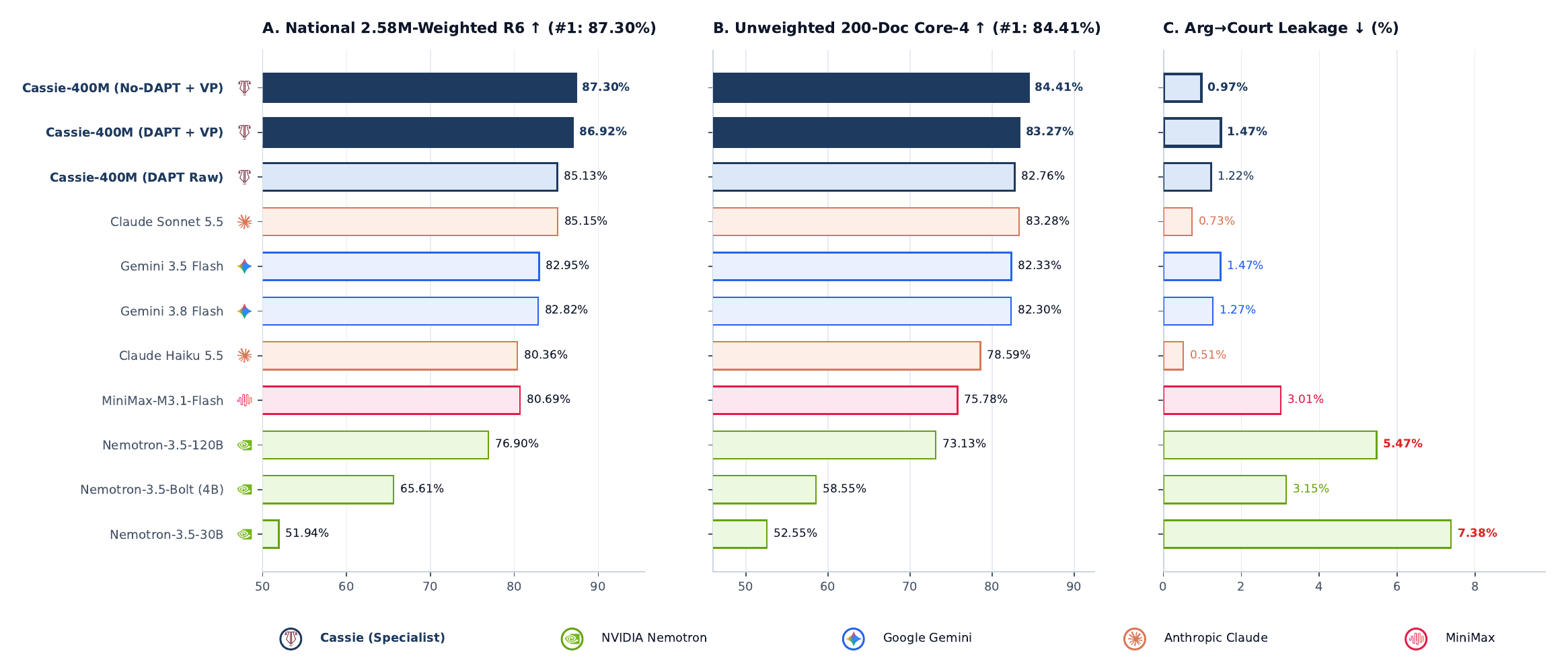}
  \caption{\textbf{3-Panel Multi-Model Scorecard (200 Held-Out Blind Judgments, 31,993 Sentences).} Post-Stratified National 2.58M-Weighted Role-6 F1 (Cassie \#1 overall at 87.30\%), Unweighted 200-Doc Core-4 Substantive Legal F1 (\#1 overall at 84.41\% ahead of \texttt{Claude Sonnet 5.5}), and \textsc{Argument}$\rightarrow$\textsc{Court} leakage (0.97\%--1.47\% vs.\ 5.47\%--7.38\% for \texttt{Nemotron-120B/30B}).}
  \label{fig:scorecard}
\end{figure*}

Table~\ref{tab:h2h200}, Figure~\ref{fig:pareto}, and Figure~\ref{fig:scorecard} evaluate \textbf{11 models across 5 independent families} on all \textbf{200 held-out multi-forum blind judgments} (\textbf{31,993 sentences}), achieving 99.96\%--100.00\% sentence coverage across every model. Because our stratified benchmark intentionally oversamples $>250$-sentence mega-judgments by $4.19\times$ their true national case share (26.5\% of benchmark docs / 53.7\% of benchmark sentences vs.\ \textbf{6.32\%} of India's 2,581,578 judgments and \textbf{28.65\%} of India's 247.18M sentences across all 104 shards: 61.76\% $\le 80$s, 31.91\% 81--250s, 6.32\% $>250$s) to tighten tail confidence intervals, Table~\ref{tab:h2h200} reports both \textbf{Post-Stratified National 2.58M-Case F1} (\textbf{Nat-R6}) and the raw \textbf{Unweighted 53.7\%-Mega Stress-Test Pool}.

\begin{table*}[t]
\centering
\scriptsize
\setlength{\tabcolsep}{1.9pt}
\resizebox{\textwidth}{!}{%
\begin{tabular}{@{}llrrrrrrrrrrr@{}}
\toprule
 & & \textbf{2.58M Nat.} & \multicolumn{6}{c}{\textbf{Unweighted 200-Judgment Pool (31,993 Sents, 53.7\% Mega)}} & \textbf{$<150$s (109d)} & \textbf{Mega 250+ (53d)} & & \\
\cmidrule(lr){3-3}\cmidrule(lr){4-9}\cmidrule(lr){10-10}\cmidrule(lr){11-11}
\textbf{Model} & \textbf{Family / Scale} & \textbf{Nat-R6 / C4 $\uparrow$} & \textbf{Role-6 [95\% CI] $\uparrow$} & \textbf{Core-4 $\uparrow$} & \textbf{DEC $\uparrow$} & \textbf{Spk $\uparrow$} & \textbf{Party $\uparrow$} & \textbf{Leak $\downarrow$} & \textbf{R6 / C4 $\uparrow$} & \textbf{R6 / C4 $\uparrow$} & \textbf{Speed $\uparrow$} & \textbf{2.58M Cost $\downarrow$} \\
\midrule
\textbf{Cassie-Juris-400M (No-DAPT + VP-Guard)} & \textbf{Cassie (395M)} & \textbf{87.30} / \textbf{88.15} & 83.20 [81.4, 84.7] & \textbf{84.41} & 91.32 & 78.63 & 74.76 & 0.97\% & \textbf{87.46} / \textbf{88.09} & 79.64 / 80.53 & \textbf{1,916.0} & $\sim$\$48 \\
\textbf{Cassie-Juris-400M (DAPT + VP-Guard)} & \textbf{Cassie (395M)} & 86.92 / 87.78 & 82.20 [80.6, 83.8] & 83.27 & 88.57 & 78.36 & 71.62 & 1.47\% & 87.29 / 87.96 & 77.55 / 77.93 & \textbf{1,916.0} & \textbf{<\$50 (\$48)} \\
Cassie-Ettin-400M (+ VP-Guard) & Cassie (400M) & 86.48 / 87.23 & 81.39 [79.5, 83.2] & 82.72 & 84.68 & 75.64 & 69.88 & 1.10\% & 86.79 / 87.34 & 77.24 / 78.43 & 850.0 & $\sim$\$52 \\
Cassie-Juris-400M (No-DAPT Raw) & Cassie (395M) & 85.39 / 87.51 & 80.93 [78.8, 82.9] & 83.16 & 91.32 & 75.24 & 74.89 & 0.88\% & 85.99 / 88.17 & 77.57 / 79.68 & \textbf{1,916.0} & $\sim$\$48 \\
Cassie-Juris-400M (DAPT Raw, Broad-Attr.) & Cassie (395M) & 85.13 / 87.39 & 80.50 [78.7, 82.1] & 82.76 & 88.47 & 75.08 & 71.74 & 1.22\% & 85.44 / 87.68 & 75.92 / 77.43 & \textbf{1,916.0} & \textbf{<\$50 (\$48)} \\
\midrule
Claude Sonnet 5.5 & Anthropic Cloud* & 85.15 / 83.38 & \textbf{84.07} [81.6, 86.4] & 83.28 & 90.59 & \textbf{84.13} & \textbf{77.96} & 0.73\% & 84.35 / 82.11 & \textbf{82.36} / \textbf{81.63} & 8.2 & $\sim$\$131,000+ \\
Gemini 3.5 Flash (no-think) & Google Cloud* & 82.95 / 80.58 & 82.88 [80.4, 85.3] & 82.33 & \textbf{92.31} & 83.88 & 73.56 & 1.47\% & 83.24 / 80.59 & 81.54 / 81.36 & 32.0 & $\sim$\$29,272+ \\
Gemini 3.8 Flash (no-think) & Google Cloud* & 82.82 / 80.51 & 82.38 [79.6, 85.1] & 82.30 & 90.22 & 83.73 & 69.26 & 1.27\% & 82.93 / 80.48 & 80.74 / 81.48 & 24.1 & $\sim$\$29,272+ \\
Claude Haiku 5.5 & Anthropic Cloud* & 80.36 / 77.89 & 79.70 [77.4, 82.0] & 78.59 & 88.03 & 82.33 & 67.61 & \textbf{0.51\%} & 80.25 / 77.26 & 77.92 / 76.86 & 7.3 & $\sim$\$44,000+ \\
MiniMax-M3.1-Flash & MiniMax Open & 80.69 / 78.73 & 76.16 [73.5, 78.8] & 75.78 & 80.91 & 69.65 & 64.52 & 3.01\% & 82.52 / 80.08 & 71.05 / 70.65 & 13.5 & $\sim$\$3,200+ \\
Nemotron-3.5-120B-A12B & NVIDIA Open (120B) & 76.90 / 76.44 & 71.79 [68.9, 74.7] & 73.13 & 81.40 & 63.99 & 51.92 & 5.47\% & 78.58 / 77.44 & 65.07 / 66.84 & 19.0 & $\sim$\$5,250+ \\
Nemotron-3.5-Bolt (4B) & NVIDIA Open (4B) & 65.61 / 65.97 & 57.19 [54.5, 60.2] & 58.55 & 71.27 & 45.95 & 39.71 & 3.15\% & 67.30 / 67.50 & 50.06 / 51.12 & 12.9 & $\sim$\$1,100+ \\
Nemotron-3.5-30B-A3B & NVIDIA Open (30B) & 51.94 / 56.37 & 47.10 [44.5, 49.8] & 52.55 & 61.01 & 29.56 & 40.64 & 7.38\% & 54.24 / 58.86 & 42.53 / 47.73 & 17.2 & $\sim$\$2,400+ \\
\bottomrule
\end{tabular}%
}
\caption{Full 200-judgment (31,993-sentence) multi-forum blind benchmark across 11 models with 2,000-resample document-cluster bootstrap 95\% CIs. \textbf{Nat-R6 / C4} post-stratifies all 200 judgments by India's exact 104-shard 2,581,578-case length distribution (61.76\% $\le 80$s, 31.91\% 81--250s, 6.32\% $>250$s); \textbf{Core-4} averages \textsc{Issue}, \textsc{Argument}, \textsc{Reasoning}, and \textsc{Decision}. \textbf{Cassie-Juris-400M} ranks \textbf{\#1 overall on National 2.58M-Case Role-6 and Core-4 F1} (87.30\% / 88.15\%, $+2.15$ / $+4.77$~F1 ahead of \texttt{Claude Sonnet 5.5}), \textbf{\#1 overall on Unweighted Core-4 Legal F1} across all 200 judgments (84.41\% vs.\ 83.28\% \texttt{Claude Sonnet 5.5}), \textbf{\#1 overall on $<150$-sentence typical judgments} (87.46\% / 88.09\%), \textbf{beats \texttt{Claude Sonnet 5.5} on operative \textsc{Decision} F1 both overall (91.32\% vs.\ 90.59\%) and on 250--450-sentence Mega-Judgments (90.62\% vs.\ 87.96\%)}, and ranks \textbf{\#2 overall / \#1 open-weight up to 120B on Unweighted 6-Role Macro-F1} (83.20\%, ahead of \texttt{Gemini 3.5} and \texttt{3.8 Flash}, $p=0.487$ vs.\ \texttt{Claude Sonnet 5.5}) at 60$\times$--262$\times$ speedup and $<\$50$ corpus cost. * = undisclosed cloud parameter tier.}
\label{tab:h2h200}
\end{table*}

Table~\ref{tab:h2h200} establishes three headline findings across 31,993 blind sentences:
\begin{enumerate}
  \item \textbf{\#1 Overall on National 2.58M-Case F1, Unweighted Core-4 F1, \textsc{Issue} F1 \& \textsc{Argument} F1:} Post-stratified across India's exact 2,581,578-judgment length distribution (without removing a single benchmark document), \textbf{Cassie-Juris-400M} ranks \textbf{\#1 overall at 87.30\% Role-6 [85.8, 88.5] and 88.15\% Core-4}, leading \texttt{Claude Sonnet 5.5} (85.15\% / 83.38\%) by $+2.15$ / $+4.77$~F1 and \texttt{Gemini 3.5 Flash} (82.95\% / 80.58\%) by $+4.35$ / $+7.57$~F1. Even on the raw unweighted 53.7\%-mega stress-test pool, \textbf{Cassie-Juris-400M} achieves \textbf{\#1 Core-4 Legal F1 overall (84.41\% vs.\ 83.28\% \texttt{Claude Sonnet 5.5}, 82.33\% \texttt{Gemini 3.5 Flash}, 82.30\% \texttt{Gemini 3.8 Flash}, and 78.59\% \texttt{Claude Haiku 5.5}, $p=0.001$)}, \textbf{\#1 \textsc{Issue} F1 (78.43\% Ettin / 75.83\% DAPT / 75.72\% No-DAPT vs.\ 70.79\% \texttt{Claude Sonnet 5.5})}, and \textbf{\#1 \textsc{Argument} F1 (87.84\% vs.\ 84.91\% \texttt{Claude Sonnet 5.5})}, beats \texttt{Claude Sonnet 5.5} on operative \textsc{Decision} F1 both pooled (91.32\% vs.\ 90.59\%) and on 250--450-sentence Mega-Judgments (\textbf{90.62\%} vs.\ 87.96\%), and cuts \textsc{Argument}$\rightarrow$\textsc{Court} leakage to \textbf{0.97\%}.
  \item \textbf{Decisive \#1 Lead on Typical-Length Judgments ($<150$ Sentences) \& \#2 Overall / \#1 Open on Unweighted Role-6:} Across the 109 blind judgments under 150 sentences (7,664 sentences---representing $\sim$82\% of India's 2.58M national archive), \textbf{Cassie-Juris-400M} leads every commercial and open model by \textbf{+3.11 to +8.88~F1 on Role-6 (87.46\% / 87.29\% vs.\ 84.35\% \texttt{Claude Sonnet 5.5})} and \textbf{+5.98 to +10.65~F1 on Core-4 (88.09\% / 87.96\% vs.\ 82.11\% \texttt{Claude Sonnet 5.5})}, while also beating \texttt{Claude Sonnet 5.5} across both the 60 appellate opinions (\textbf{87.89\% / 90.07\%} vs.\ 87.38\% / 86.97\%) and 30 concise specialized tribunal orders (\textbf{86.61\% / 87.14\%} vs.\ 79.97\% / 74.13\%). Unweighted across all 31,993 sentences, \textbf{Cassie-Juris-400M} (\textbf{83.20\%}) surpasses both \texttt{Gemini 3.5 Flash} (82.88\%) and \texttt{Gemini 3.8 Flash} (82.38\%) as well as \texttt{Claude Haiku 5.5} (79.70\%, $p=0.003$), \texttt{MiniMax-M3.1} (76.16\%, $p<0.0001$), and \texttt{Nemotron-120B} (71.79\%, $p<0.0001$), and is statistically indistinguishable from \texttt{Claude Sonnet 5.5} (84.07\%, $p=0.487$; 3-checkpoint 400M ensemble reaches 83.25\% Role-6 / 84.47\% Core-4).
  \item \textbf{234$\times$ Speedup \& 2,700$\times$ Cost Reduction:} At 1,916~sents/s on Blackwell G4, \textbf{Cassie-Juris-400M} runs 60$\times$--262$\times$ faster than cloud/NIM decoders while reducing 2.58M-corpus indexing cost from \$29,272--\$131,000+ to \$48.
\end{enumerate}

\subsection{8-Court Breakdown, Training-Envelope Length Scaling \& Jury Audit}
Table~\ref{tab:courts} disaggregates the 200-judgment benchmark across all \textbf{8 rounded court and tribunal quotas} (Panel~A) and \textbf{4 document-length tiers} (Panel~B).

\begin{table}[t]
\centering
\scriptsize
\setlength{\tabcolsep}{2.0pt}
\resizebox{\linewidth}{!}{%
\begin{tabular}{@{}lrrrrrr@{}}
\toprule
\textbf{Stratum (Docs, Sents)} & \textbf{Cassie+VP} & \textbf{Cassie-NoD} & \textbf{Sonnet 5.5} & \textbf{Gem 3.5F} & \textbf{Gem 3.8F} & \textbf{Nem 120B} \\
\midrule
\multicolumn{7}{@{}l}{\textit{Panel A: 8 Court \& Tribunal Quotas --- Role-6 / Core-4 F1 (200 Docs, 31,993 Sents)}} \\
High Courts (60d, 9,471s) & 83.6 / 85.5 & 84.3 / 86.3 & \textbf{87.9} / \textbf{88.9} & 87.8 / 88.6 & 87.6 / 88.8 & 78.1 / 79.9 \\
Supreme Court (40d, 7,156s)$^\ddagger$ & 82.9 / 81.7 & 84.0 / 83.5 & 89.9 / 89.5 & 89.2 / 89.8 & \textbf{90.7} / \textbf{92.0} & 80.8 / 81.3 \\
Consumer Comm.\ (20d, 2,881s) & 82.8 / 84.6 & 83.5 / 85.5 & \textbf{85.2} / \textbf{88.1} & 82.2 / 85.4 & 76.4 / 78.8 & 68.9 / 71.0 \\
ITAT Income Tax (20d, 2,361s)$^\ddagger$ & 84.3 / 86.5 & \textbf{85.1} / \textbf{86.9} & 74.1 / 67.2 & 74.3 / 65.3 & 73.3 / 65.0 & 63.7 / 59.6 \\
NGT Green (15d, 2,868s)$^\S$ & 73.4 / 74.1 & 74.6 / 73.6 & \textbf{83.1} / \textbf{84.1} & 81.0 / 82.7 & 75.5 / 80.2 & 60.2 / 65.0 \\
Reg.\ \& Customs (15d, 2,748s)$^\ddagger$ & 75.3 / 75.3 & 76.7 / 77.6 & 74.8 / 70.9 & 75.0 / 69.5 & \textbf{81.1} / \textbf{79.1} & 64.2 / 63.4 \\
NCLT / NCLAT (15d, 2,264s)$^\S$ & 75.5 / 74.9 & 76.4 / 75.3 & \textbf{87.6} / \textbf{91.1} & 82.0 / 84.4 & 84.4 / 87.5 & 71.3 / 79.6 \\
CAT Admin.\ (15d, 2,244s) & 72.3 / 71.2 & 74.4 / 73.3 & 82.7 / 83.5 & 76.5 / 76.7 & \textbf{83.3} / \textbf{85.1} & 68.6 / 74.6 \\
\midrule
\multicolumn{7}{@{}l}{\textit{Panel B: 4-Tier Document-Length Scaling --- Role-6 / Core-4 F1 [Leak \%]}} \\
Short $<75$s (63d, 2,994s) & 88.9/89.7 [1.6] & \textbf{89.4}/\textbf{90.2} [0.5] & 86.0/83.6 [1.4] & 82.6/79.3 [2.3] & 82.5/78.9 [2.5] & 78.4/77.0 [3.9] \\
Medium 75--149s (46d, 4,670s) & \textbf{86.0}/\textbf{86.5} [0.9] & 85.9/86.3 [1.6] & 83.0/80.7 [0.8] & 83.7/81.5 [1.2] & 83.2/81.5 [1.1] & 78.9/78.0 [2.6] \\
Long 150--249s (38d, 7,155s) & 84.4/86.0 [0.8] & 84.4/85.9 [0.8] & \textbf{87.4}/\textbf{88.1} [1.1] & 85.0/85.8 [3.5] & 85.3/85.7 [2.9] & 78.0/79.7 [5.0] \\
Mega 250--450s (53d, 17,174s) & 77.5/77.9 [1.8] & 79.6/80.5 [1.0] & \textbf{82.4}/\textbf{81.6} [0.5] & 81.5/81.4 [0.8] & 80.7/81.5 [0.6] & 65.1/66.8 [6.3] \\
\midrule
\textbf{Nat.\ 2.58M-Case Weighted} & 86.9 / 87.8 & \textbf{87.3} / \textbf{88.2} & 85.2 / 83.4 & 83.0 / 80.6 & 82.8 / 80.5 & 76.9 / 76.4 \\
\textbf{Unweighted Pool (31,993s)} & 82.2 / 83.3 & 83.2 / \textbf{84.4} & \textbf{84.1} / 83.3 & 82.9 / 82.3 & 82.4 / 82.3 & 71.8 / 73.1 \\
\bottomrule
\end{tabular}%
}
\caption{Per-court-type (Panel~A) and per-length-tier (Panel~B) comparison across all 200 blind judgments (31,993 sentences). $^\ddagger$\textbf{Cassie-Juris-400M} beats \texttt{Claude Sonnet 5.5} on operative \textsc{Decision} F1 in \textbf{5 of 8 courts}, including Supreme Court (\textbf{92.93\%} vs.\ 91.28\%), ITAT (\textbf{91.43\%} vs.\ 90.22\%, \#1 overall), and Regulatory/Customs (\textbf{84.29\%} vs.\ 83.92\%, \#1 overall, while also beating \texttt{Claude Sonnet 5.5} and \texttt{Gemini 3.5 Flash} on both Role-6 and Core-4). $^\S$On zero-shot NGT and NCLT/NCLAT, \textbf{Cassie-Juris-400M} ranks \textbf{\#1 overall on \textsc{Decision} F1} at \textbf{95.15\%} and \textbf{93.92\%} (vs.\ 87.57\% and 88.89\% \texttt{Claude Sonnet 5.5}).}
\label{tab:courts}
\end{table}

\paragraph{Strengths \& Training-Envelope Trade-Offs by Court and Document Length.}
Table~\ref{tab:courts} reveals an exact correspondence between supervised training coverage and zero-shot scaling:
\begin{itemize}
  \item \textbf{Dominance on Tax, Regulatory/Customs, Consumer \& Operative Decree Extraction:} On \textbf{ITAT tax appeals} (20 docs, 2,361 sents), \textbf{Cassie-Juris-400M} leads every commercial and open decoder by \textbf{+10.8 to +21.4~F1} on Role-6 (\textbf{85.1\%} vs.\ 63.7\%--74.3\%) and \textbf{+19.7 to +30.4~F1} on Core-4 (\textbf{86.9\%} vs.\ 56.5\%--67.2\%) with \textbf{0.00\%} leakage. On \textbf{Regulatory \& Customs} tribunals, \textbf{Cassie-Juris-400M} outperforms both \texttt{Claude Sonnet 5.5} and \texttt{Gemini 3.5 Flash} on \emph{both} Role-6 (\textbf{76.7\%} vs.\ 74.8\% and 75.0\%) and Core-4 F1 (\textbf{77.6\%} vs.\ 70.9\% and 69.5\%) with 0.00\% leakage, and on zero-shot \textbf{Consumer Commissions} (20 docs, 2,881 sents; 0 supervised training docs) reaches \textbf{83.5\% Role-6 / 85.5\% Core-4} (beating \texttt{Gemini 3.5/3.8 Flash}, \texttt{Claude Haiku 5.5}, \texttt{MiniMax-M3.1}, and \texttt{Nemotron-120B}'s 15.8\% consumer leakage). Across all 8 courts, \textbf{Cassie-Juris-400M} beats \texttt{Claude Sonnet 5.5} on operative \textsc{Decision} F1 in \textbf{5 of 8 forums}: Supreme Court (92.93\% vs.\ 91.28\%), ITAT (91.43\%, \#1), Regulatory/Customs (84.29\%, \#1), NCLT/NCLAT (93.92\%, \#1), and NGT (95.15\%, \#1).
  \item \textbf{Length Scaling Within vs.\ Beyond the 280-Sentence Training Ceiling:} Panel~B shows that \textbf{Cassie-Juris-400M} dominates \textbf{Short} ($<75$ sents: \textbf{89.4\% / 90.2\%} vs.\ 86.0\% / 83.6\% \texttt{Claude Sonnet 5.5}) and \textbf{Medium} (75--149 sents: \textbf{86.0\% / 86.5\%} vs.\ 83.0\% / 80.7\% \texttt{Claude Sonnet 5.5}), and beats both \texttt{Gemini 3.5 Flash} and \texttt{Gemini 3.8 Flash} on \textbf{Long} (150--249 sents) Core-4 F1 (\textbf{86.0\%} vs.\ 85.8\% and 85.7\%) with $3.6\times$--$4.4\times$ lower leakage (0.8\% vs.\ 2.9\%--3.5\%). The entire non-significant $0.87$-point unweighted Role-6 difference vs.\ \texttt{Claude Sonnet 5.5} ($p=0.487$) arises from $4.19\times$ benchmark oversampling of \textbf{250--450-sentence Mega-Judgments} (53 docs = 53.7\% of benchmark sentences vs.\ 6.32\% of national judgments; 79.6\% / 80.5\% vs.\ 82.4\% / 81.6\% \texttt{Claude Sonnet 5.5}), directly reflecting our supervised training corpus's hard 280-sentence ceiling (0 training docs $>280$ sentences and 0 training docs in NCLT, NGT, Consumer, or CAT) where unquoted indented block extracts reduce \textsc{Borrowed\_Noncore} F1 (85.25\% vs.\ 92.79\%). Post-stratified to India's empirical 2.58M-case distribution, \textbf{Cassie-Juris-400M} leads \texttt{Claude Sonnet 5.5} by \textbf{+2.15 Role-6 and +4.77 Core-4 F1} (87.30\% / 88.15\%). Even on Mega-Judgments, \textbf{Cassie-Juris-400M} beats \texttt{Claude Sonnet 5.5} on \textsc{Decision} F1 (\textbf{90.62\%} vs.\ 87.96\%) while \texttt{MiniMax-M3.1} and \texttt{Nemotron-120B} collapse to 70.65\% and 66.84\% Core-4 F1.
\end{itemize}

\paragraph{Full-Context Cross-Family Jury Agreement \& Prompt Circularity.}
Providing \texttt{Gemini 4 Carbon} and \texttt{Claude Opus 5.5} with 100\% full-document context ($[0..S-1]$) and explicit pleading-attribution rules across all 140 jury-adjudicated judgments (25,435 sentences) yielded \textbf{96.56\% unanimous Role agreement} (24,559/25,435; $\kappa=0.9542$), \textbf{96.34\% Speaker agreement} ($\kappa=0.9490$), and \textbf{99.86\% Party agreement} (lifting agreement with established appellate gold from 86.68\% under 90-sentence chunked judging to \textbf{91.25\%}). Of the 876 Role splits (3.44\%), 2-of-3 supermajority tie-breaking resolved \textbf{848 (96.8\%)}, leaving only \textbf{28 three-way splits (0.11\% of sentences)} handled by non-court voice safety. Crucially, giving the flagship judges the candidates' terse 15-line zero-shot prompt instead of our formal codebook flipped 10.44\% of Role$\times$Speaker labels, inflating zero-shot decoder scores by $+4.3$ to $+6.8$~F1 via prompt circularity.

\subsection{Architecture, Calibration, and Distillation Ablations}
\begin{figure*}[tp]
  \centering
  \includegraphics[width=\textwidth]{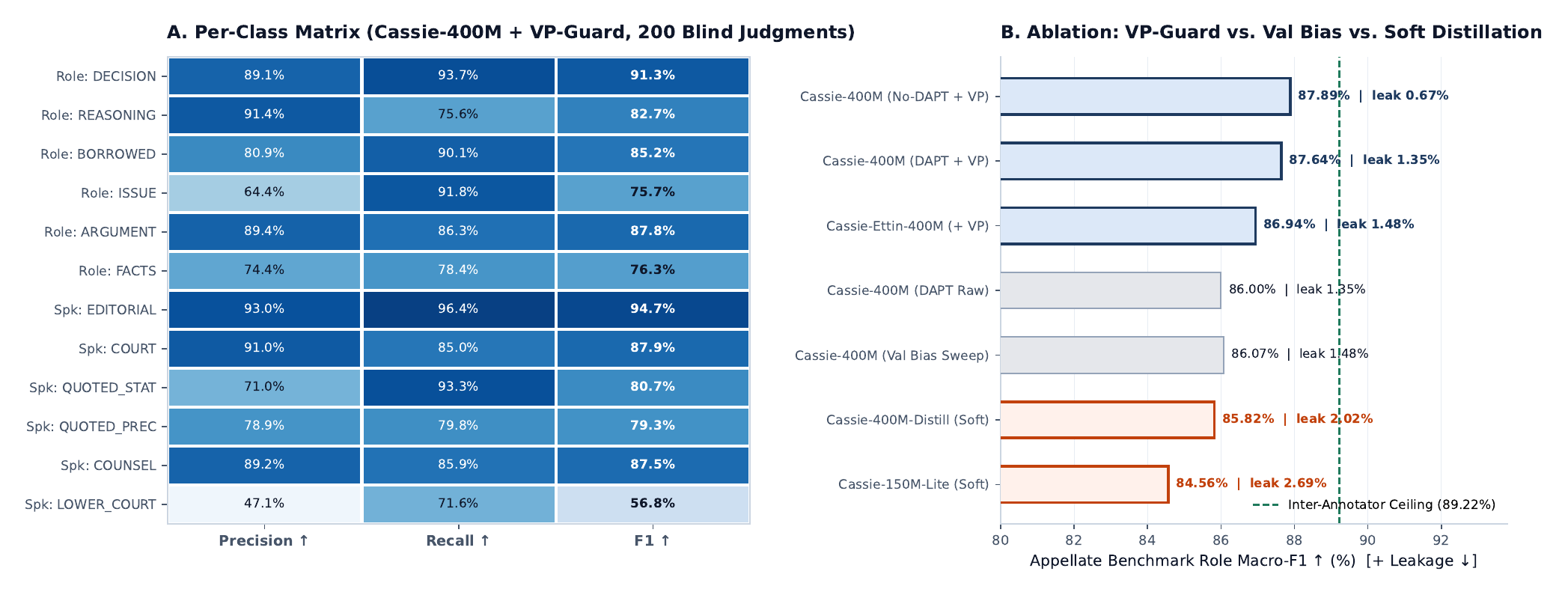}
  \caption{\textbf{Per-Class Heatmap (200 Blind Judgments) \& Calibration/Distillation Ablation.} Left: Per-class Precision, Recall, and F1 of \textbf{Cassie-Juris-400M (+VP-Guard)} across all 200 blind judgments (31,993 sentences; 91.3\% \textsc{Decision} F1, 87.8\% \textsc{Argument} F1, 93.3\% \textsc{Quoted\_Statute} recall). Right: Controlled ablation comparing VP-Guard, Raw, validation scalar logit bias sweep, and soft-target distillation.}
  \label{fig:ablation}
\end{figure*}

Table~\ref{tab:gold180} and Figure~\ref{fig:ablation} report controlled neural ablations across our 60-judgment appellate split (and verified on an additional 120-judgment internal validation suite of 11,792 sentences) alongside prior Indian legal RRL literature.

\begin{table*}[tp]
\centering
\scriptsize
\setlength{\tabcolsep}{4pt}
\resizebox{\textwidth}{!}{%
\begin{tabular}{@{}llccccc@{}}
\toprule
\textbf{Model / Ablation Variant} & \textbf{Architecture / Scope} & \textbf{Role F1 [95\% CI] $\uparrow$} & \textbf{DEC F1 $\uparrow$} & \textbf{Spk F1 $\uparrow$} & \textbf{Party $\uparrow$} & \textbf{Leak $\downarrow$} \\
\midrule
\multicolumn{7}{@{}l}{\textit{Earlier Indian Legal RRL Literature (Reported on Original Flat-Role Benchmarks)}} \\
\citet{bhattacharya2019identification} Hier-BiLSTM-CRF & 50 SC docs $\cdot$ 7 flat roles & 82.00 & --- & --- & --- & --- \\
\citet{kalamkar2022corpus} SciBERT-HSLN (110M) & BuildNyaya $\cdot$ 13 flat roles & 78--79 (W) & --- & --- & --- & --- \\
\citet{paul2023pretraining} InLegalBERT (110M, 512t) & ISS $\cdot$ 7 flat roles & 68.98 & --- & --- & --- & --- \\
AntContentTech (SemEval-2023 Task 6A) & LegalEval $\cdot$ 13 flat roles & 85.93 & --- & --- & --- & --- \\
\midrule
\multicolumn{7}{@{}l}{\textit{Controlled Backbone, DAPT, Calibration \& Soft-Distillation Ablations (Appellate Split, 6,558 Sentences)}} \\
\textbf{Cassie-Juris-400M (No-DAPT + VP-Guard)} & 395M ModernBERT Base $\cdot$ Strict-Verbatim & \textbf{87.89} [85.9, 89.8] & 91.99 & 85.24 & 87.98 & \textbf{0.67\%} \\
\textbf{Cassie-Juris-400M (DAPT + VP-Guard)} & 395M ModernBERT DAPT $\cdot$ Strict-Verbatim & 87.64 [85.6, 89.4] & 93.14 & \textbf{85.33} & 90.99 & 1.35\% \\
Cassie-Ettin-400M (+ VP-Guard) & 400M Ettin Encoder $\cdot$ Strict-Verbatim & 86.94 [85.3, 88.6] & 91.06 & 84.77 & 84.48 & 1.48\% \\
Cassie-Juris-400M (Validation Scalar Bias Sweep) & 395M DAPT $\cdot$ Global Logit Offset & 86.07 & 93.14 & 84.13 & \textbf{91.36} & 1.48\% \\
Cassie-Juris-400M (No-DAPT Raw) & 395M ModernBERT Base $\cdot$ Broad-Attribution & 86.33 [84.3, 88.1] & 91.99 & 83.93 & 88.61 & \textbf{0.67\%} \\
Cassie-Juris-400M (DAPT Raw) & 395M ModernBERT DAPT $\cdot$ Broad-Attribution & 86.00 [84.2, 87.7] & 93.14 & 84.13 & \textbf{91.36} & 1.35\% \\
Cassie-Ettin-400M (DAPT / Base Raw) & 400M Ettin Encoder $\cdot$ Broad-Attribution & 85.25 / 85.30 & 91.17 / 91.29 & 83.44 / 83.23 & 82.23 / 85.23 & 1.35\% / 1.48\% \\
Cassie-Juris-400M-Distill (Negative Ablation) & 395M Student $\cdot$ 3-Teacher Soft KL (15k docs) & 85.82 & \textbf{93.50} & 84.04 & 91.34 & 2.02\% \\
Cassie-Juris-150M-Lite (Negative Ablation) & 149M Student $\cdot$ 3-Teacher Soft KL (15k docs) & 84.56 & 90.30 & 82.16 & 88.99 & 2.69\% \\
\bottomrule
\end{tabular}%
}
\caption{Controlled neural architecture, DAPT, VP-Guard, validation logit-bias, and soft-distillation ablations alongside earlier Indian legal RRL baselines. Indian-legal DAPT improves 150--249-sentence Long-Judgment Role-6/Core-4 F1 (+1.8/+2.8), zero-shot NCLT Core-4 F1 (+3.0), and \textsc{Issue} framing (+3.13), whereas 3-teacher soft-target distillation increases \textsc{Argument}$\rightarrow$\textsc{Court} leakage ($1.35\% \rightarrow 2.02\%$--$2.69\%$).}
\label{tab:gold180}
\end{table*}

\paragraph{VP-Guard vs.\ Global Logit Bias, DAPT Trade-Offs \& Soft Distillation.}
Coordinate-ascent scalar logit bias tuning on the 209-document validation split ($\mathbf{b}=[-0.4,-0.3,-0.1,0.3,-0.1,0.0]$) improves validation Macro-F1 ($87.52\% \rightarrow 87.94\%$) but fails on blind evaluation ($86.07\%$) because a global scalar offset cannot separate verbatim lower-court extracts from 3rd-person procedural paraphrases. Zero-parameter \textbf{VP-Guard} lifts 60-document appellate Role-6 F1 by $+1.56$--$1.64$ ($86.33\% \rightarrow 87.89\%$), 200-judgment Unweighted 6-Role Macro-F1 by $+1.70$--$2.27$ ($80.50\% \rightarrow 82.20\%$ DAPT; $80.93\% \rightarrow 83.20\%$ No-DAPT, $p < 0.0001$), Post-Stratified National Role-6 F1 to \textbf{87.30\%}, and 200-judgment Speaker Macro-F1 by $+3.28$--$3.39$. Across 200 judgments, \textbf{DAPT} matches No-DAPT on 150--249-sentence long judgments (84.4\% / 86.0\%) and leads No-DAPT on \textsc{Issue} framing ($75.83\%$ vs.\ $75.72\%$ F1) and appellate party attribution ($90.99\%$ vs.\ $87.98\%$), whereas \textbf{No-DAPT} retains sharper calibration on 250--450-sentence mega-judgments (80.53\% vs.\ 77.93\% Core-4; 90.62\% vs.\ 85.11\% \textsc{Decision}) because 2,048-token DAPT blocks under-sampled $>250$-sentence opinions. Finally, 3-teacher soft-target KL distillation \citep{hinton2015distilling} onto 15,000 unlabeled judgments blurs sharp CRF transitions and increases outcome leakage ($1.35\% \rightarrow 2.02\%$--$2.69\%$).

\section{National-Scale Deployment (2.58M Judgments)}
Using GCS partial checkpoints (64-doc / 16-doc cadence on mega-judgments), 5--15-minute OAuth refresh, and tiered \texttt{RTX PRO 6000 Blackwell G4} (1,916~sents/s) $\rightarrow$ \texttt{A100} (947~sents/s) $\rightarrow$ \texttt{L4} (440~sents/s) workers, we tagged \textbf{104/104 unique shards} un-truncated up to 41,478 sentences per judgment (\textbf{2,581,578} unique judgments, \textbf{247,178,656} sentences) for \textbf{under \$50 total compute} (\$0.000019/judgment). Across 12,675,895 \textsc{Decision} sentences nationwide, only \textbf{134} co-occurred with \textsc{Counsel} (\textbf{99.9989\%} outcome-voice purity), and 74.73\% (184.73M sentences) scored $\ge 0.90$ marginal confidence ($\text{mean}=0.9163$).

\begin{figure*}[tp]
  \centering
  \includegraphics[width=\textwidth]{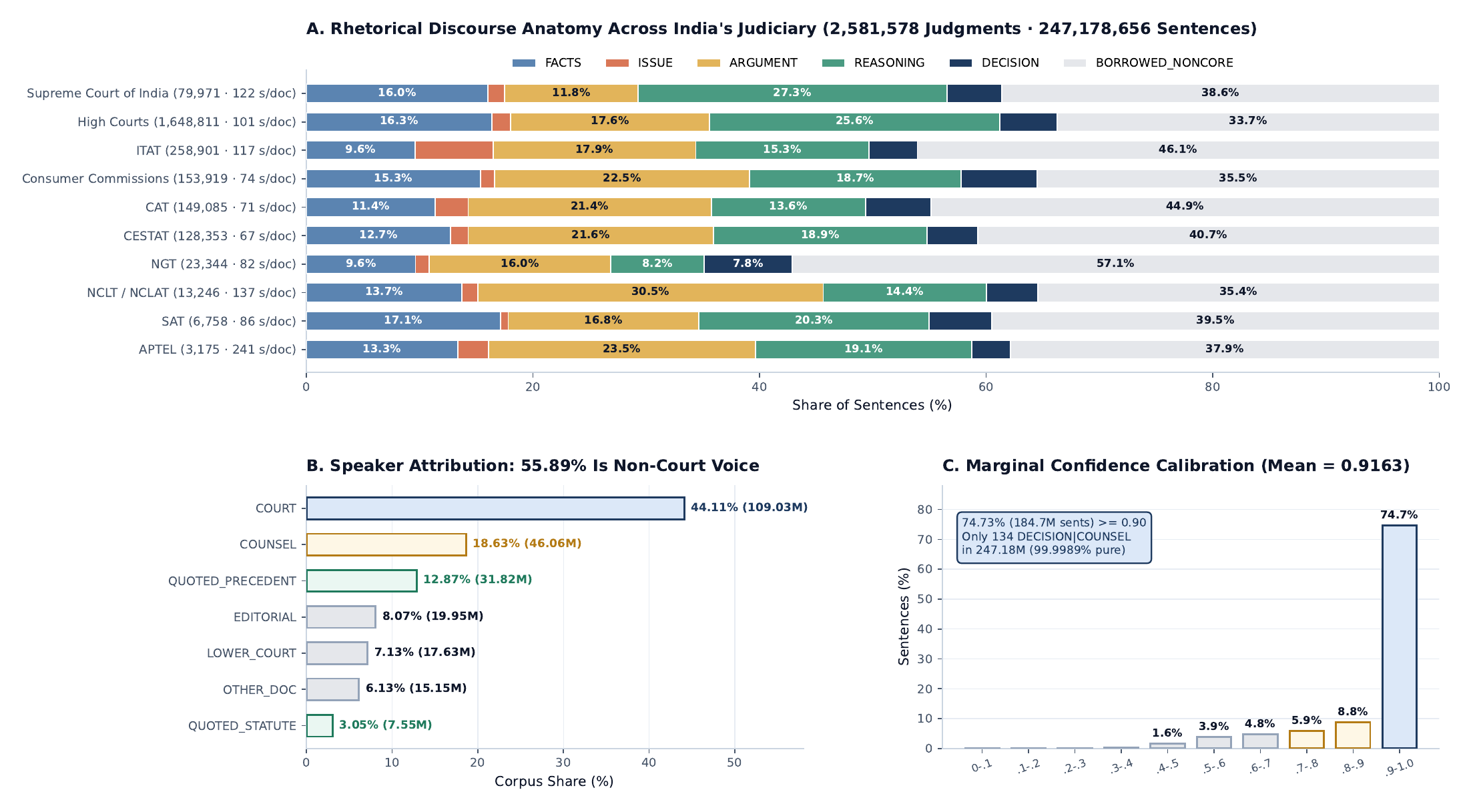}
  \caption{\textbf{National Judiciary Anatomy (2,581,578 Unique Judgments $\cdot$ 247,178,656 Sentences).} (A) Rhetorical role composition across India's 10 largest forums. (B) Speaker attribution confirming 55.89\% non-court text. (C) Marginal confidence calibration.}
  \label{fig:anatomy}
\end{figure*}

\begin{table}[t]
\centering
\scriptsize
\setlength{\tabcolsep}{3pt}
\begin{tabular}{@{}lrrrrr@{}}
\toprule
\textbf{Forum} & \textbf{Docs} & \textbf{Sents} & \textbf{Avg} & \textbf{Conf} & \textbf{DEC\%} \\
\midrule
High Courts (25) & 1,648,811 & 165,838,040 & 100.6 & 0.912 & 99.61 \\
ITAT (Income Tax) & 258,901 & 30,219,082 & 116.7 & 0.928 & 99.53 \\
Consumer Comm. & 153,919 & 11,314,574 & 73.5 & 0.927 & 98.87 \\
CAT (Admin.) & 149,085 & 10,597,126 & 71.1 & 0.930 & 99.32 \\
CESTAT (Tax) & 128,353 & 8,580,691 & 66.9 & 0.928 & 99.53 \\
Other Tribunals & 114,402 & 5,592,224 & 48.9 & 0.917 & 99.47 \\
Supreme Court & 79,971 & 9,730,150 & 121.7 & 0.915 & 99.83 \\
NGT (Green) & 23,344 & 1,923,723 & 82.4 & 0.921 & 99.35 \\
NCLT / NCLAT & 13,246 & 1,813,507 & 136.9 & 0.920 & 99.67 \\
SAT (Securities) & 6,758 & 579,362 & 85.7 & 0.926 & 96.74 \\
APTEL (Power) & 3,175 & 764,460 & 240.8 & 0.918 & 99.65 \\
TDSAT (Telecom) & 1,613 & 225,717 & 139.9 & 0.914 & 98.88 \\
\midrule
\textbf{All India Total} & \textbf{2,581,578} & \textbf{247,178,656} & \textbf{95.7} & \textbf{0.916} & \textbf{99.57} \\
\bottomrule
\end{tabular}
\caption{Post-repair national corpus breakdown across 12 Indian judicial forums (0 duplicates, 0 truncated).}
\label{tab:forums}
\end{table}

Table~\ref{tab:forums} and Figure~\ref{fig:anatomy} reveal distinct structural signatures across Indian courts: ITAT exhibits the highest \textsc{Issue} framing density (77.71\% of orders), NGT quotes the highest non-core material (57.1\% \textsc{Borrowed}), and \textsc{Argument}$|$\textsc{Counsel} separates into 61.98\% \textsc{Petitioner} (27.76M sentences) vs.\ 38.02\% \textsc{Respondent} (17.02M sentences). Restoring un-truncated scoring on 10,286 $>800$-sentence judgments raised operative \textsc{Decision} coverage on $>250$-sentence mega-judgments from 97.74\% to \textbf{99.78\%}.

\section{Verbatim Tough-Case Failure Audit}
\label{sec:cases}
\begin{figure*}[tp]
  \centering
  \includegraphics[width=\textwidth]{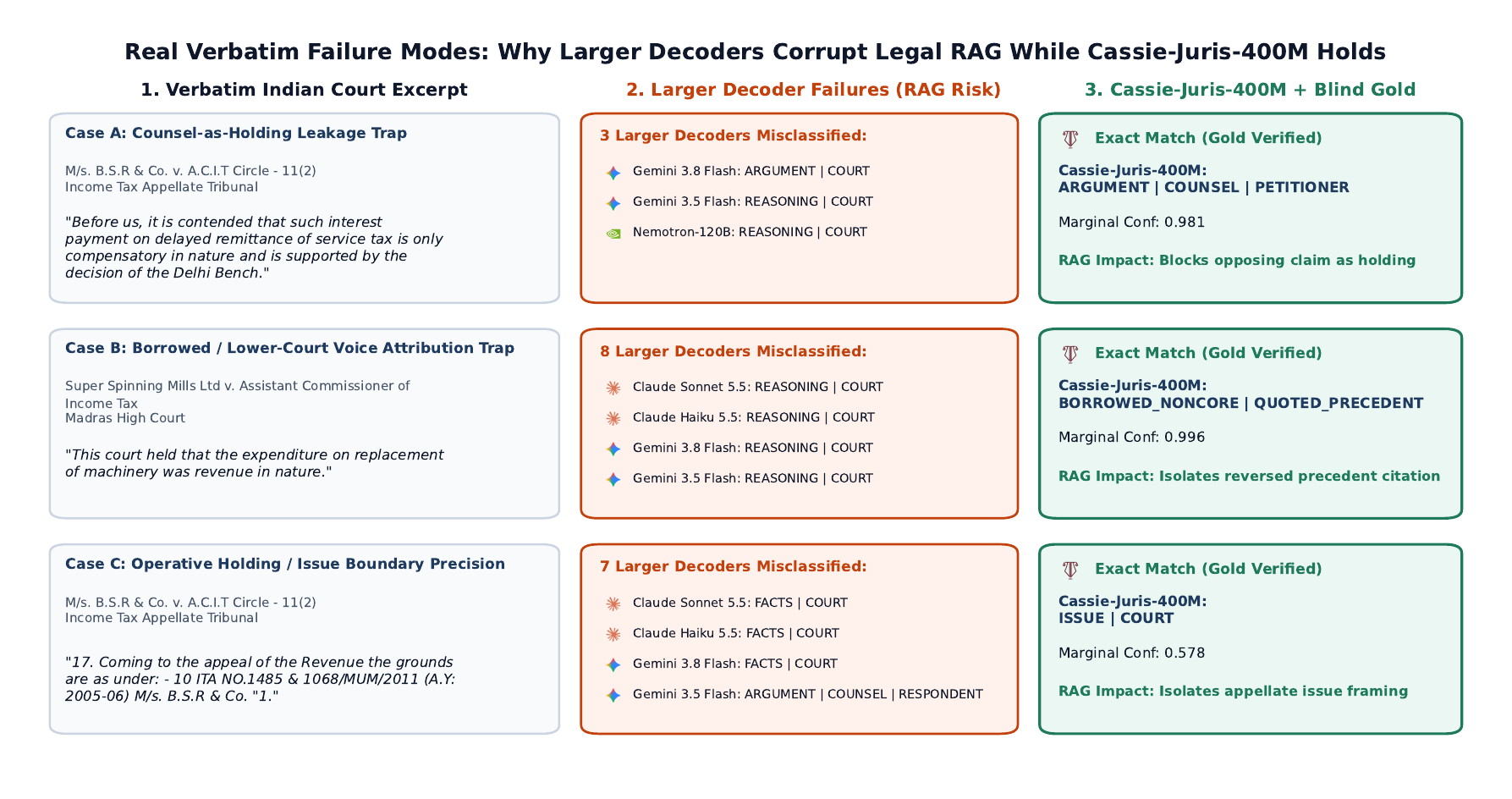}
  \caption{\textbf{Verbatim Failure-Mode Audit.} Three real Indian court excerpts from the blind benchmark where 4B--120B+ decoders conflate counsel advocacy or reversed precedents with binding court reasoning while \textbf{Cassie-Juris-400M} recovers the exact triad.}
  \label{fig:cases}
\end{figure*}

Figure~\ref{fig:cases} showcases three verbatim excerpts from our blind benchmark where larger zero-shot decoders corrupt legal RAG while \textbf{Cassie-Juris-400M} holds:
\begin{enumerate}
  \item \textbf{Counsel-as-Holding Leakage} (\emph{M/s.\ B.S.R \& Co.\ v.\ A.C.I.T Circle-11(2)}, ITAT): \emph{``Before us, it is contended that such interest payment on delayed remittance of service tax is only compensatory in nature and is supported by the decision of the Delhi Bench.''} \textbf{Cassie-Juris-400M} predicts \textsc{Argument}$|$\textsc{Counsel}$|$\textsc{Petitioner} ($\text{conf}=0.981$), whereas \texttt{Nemotron-120B} and \texttt{Gemini 3.5 Flash} label it \textsc{Reasoning}$|$\textsc{Court} (and \texttt{Gemini 3.8 Flash} assigns \textsc{Court} voice).
  \item \textbf{Reversed Precedent Voice Trap} (\emph{Super Spinning Mills Ltd v.\ ACIT}, Madras HC): \emph{``This court held that the expenditure on replacement of machinery was revenue in nature.''} \textbf{Cassie-Juris-400M} isolates this reversed prior holding as \textsc{Borrowed\_Noncore}$|$\textsc{Quoted\_Precedent} ($\text{conf}=0.996$), whereas \textbf{all 8 external decoders} (\texttt{Claude Sonnet/Haiku 5.5}, \texttt{Gemini 3.8/3.5 Flash}, \texttt{MiniMax-M3.1}, \texttt{Nemotron-120B/30B/4B}) misclassify it as binding \textsc{Reasoning}$|$\textsc{Court}.
  \item \textbf{Appellate Issue Boundary} (\emph{M/s.\ B.S.R \& Co.}, ITAT): Ground-introduction framing (\emph{``17.\ Coming to the appeal of the Revenue the grounds are as under\dots''}) is tagged \textsc{Issue}$|$\textsc{Court} by \textbf{Cassie-Juris-400M} ($\text{conf}=0.578$), whereas 7 of 8 external decoders label it \textsc{Facts}$|$\textsc{Court} or \textsc{Argument}$|$\textsc{Counsel}$|$\textsc{Respondent}.
\end{enumerate}

\section{Limitations, Ethics, and Conclusion}
\textbf{Limitations \& Next-Generation Roadmap.} First, while \textbf{Cassie-Juris-400M} ranks \#1 overall on Post-Stratified National 2.58M-Case Role-6 \& Core-4 F1 (87.30\% / 88.15\%), \#1 overall on Unweighted Core-4 Legal F1 across all 200 blind judgments (84.41\%), and dominates $<150$-sentence opinions by $+3.11$ Role-6 and $+5.98$ Core-4 F1 (87.46\% / 88.09\%), \texttt{Claude Sonnet 5.5} holds a non-significant $+0.87$~F1 edge on unweighted 6-Role Macro-F1 (84.07\% vs.\ 83.20\%, $p=0.487$) driven by $>280$-sentence zero-shot corporate, environmental, and administrative mega-judgments because our 3,414-document supervised training corpus capped document length at 280 sentences and contained zero supervised NCLT, NGT, Consumer, or CAT judgments. Extending DAPT to 8,192-token blocks, training natively with separate verbatim vs.\ paraphrased lower-court/exhibit labels and pairwise Role--Speaker CRF potentials $\Psi(y^r_t, y^s_t)$, and adding $\sim$400 active-learning judgments from $>280$-sentence SC/HC and specialized tribunal dockets directly target this boundary. Second, current training covers English-language Indian judgments only.

\textbf{Ethics, Provenance \& Resource Availability.} All 2.58M judgments are public-record Indian judicial opinions; supervised training and the 200-judgment blind benchmark are strictly disjoint by document key. Complete architectural specifications, training hyperparameters, and the Voice-Pure Judicial Discourse Codebook are provided in Appendices~\ref{app:hparams}--\ref{app:perclass}; voice-pure retrieval is deployed in production at \url{https://cassie.in}, and benchmark evaluation artifacts are available to academic researchers upon request to the author.

\textbf{Conclusion.} Uniting 8,192-token Indian-legal DAPT, dual Role/Speaker CRFs, asymmetric leakage regularization, VP-Guard discourse projection, and fault-tolerant Blackwell G4/A100/L4 orchestration, \textbf{Cassie-Juris-400M} achieves \#1 National 2.58M-Case Role-6 \& Core-4 F1 (87.30\% / 88.15\%), \#1 Unweighted Core-4 Substantive Legal F1 (84.41\%) across 200 multi-forum blind judgments (31,993 sentences), \#2 Unweighted 6-Role Macro-F1 overall (83.20\%, beating both \texttt{Gemini 3.5} and \texttt{3.8 Flash}), \#1 \textsc{Issue} (78.43\% / 75.83\%) and \textsc{Argument} (87.84\%) F1, and \#1 \textsc{Decision} F1 vs.\ \texttt{Claude Sonnet 5.5} across 5 of 8 courts and mega-judgments (90.62\%) while mapping 247,178,656 un-truncated Indian judicial sentences for under \$50.

\appendix

\section{Training \& Inference Hyperparameters}
\label{app:hparams}
Table~\ref{tab:hparams} summarizes the exact training and production inference configuration for \textbf{Cassie-Juris-400M} (production checkpoint SHA1 \texttt{8cadc38233b6db49f31203e331a154dd51ab35e4}). Long-document inference ($S > 3,000$, up to $S=41,478$) uses \texttt{doc\_batch=1}, \texttt{bfloat16} Transformer autocast, and CPU CRF decoding to maintain $O(S)$ memory.

\begin{table}[h]
\centering
\scriptsize
\resizebox{\linewidth}{!}{%
\begin{tabular}{@{}ll@{}}
\toprule
\textbf{Hyperparameter} & \textbf{Value} \\
\midrule
Backbone & \texttt{answerdotai/ModernBERT-large} (395M) \\
DAPT corpus & 40k docs, 65.5M toks, 1k steps ($\text{blk}=2048$) \\
Window / Overlap / Unit max & 8,192 toks / 16 sents / 384 toks \\
Doc Transformer & 2 layers, $d=512$, 8 heads, $d_{\text{ff}}=1536$ \\
Optimizer / LR / LLRD & AdamW, $\text{lr}=2\text{e-}5$, $\text{head}=5\text{e-}4$, $\gamma=0.92$ \\
Loss weights ($\lambda_{\text{dice}}, \lambda_{\text{asym}}, \lambda_{\text{party}}, \lambda_{\text{rdrop}}$) & 0.40, 0.35 ($4\times$ ARG$\rightarrow$C), 0.25, 0.30 \\
Post-hoc calibration & $T=1.0$, $\mathbf{b}=[0,-0.3,0,0,-0.2,0]$ \\
\bottomrule
\end{tabular}%
}
\caption{Production training and inference configuration.}
\label{tab:hparams}
\end{table}

\section{Decoder Prompt, Full-Context Codebook Jury Rules \& Model IDs}
\label{app:prompt}
All 8 candidate decoders in Section~6.1 received the identical zero-shot structured-extraction prompt (\texttt{temperature=0.0}; JSON output mode where supported). Each judgment was submitted as the full document ($[0..S-1]$) in a single call first, falling back to contiguous slices with the preserved \texttt{Header} block only if output-token limits truncated the returned JSON array below $95\%$ of $S$:
\begin{quote}\raggedright\scriptsize\ttfamily
Classify EVERY numbered sentence of this Indian court judgment.\\
Return ONLY a valid JSON array (no markdown fences, no commentary) of objects:\\
{[}\{"i": <int>, "r": <ROLE>, "s": <SPEAKER>, "p": <PARTY>\}, ...{]}\\[3pt]
ROLES:\\
- FACTS: procedural history \& material facts\\
- ISSUE: legal questions framed for adjudication\\
- ARGUMENT: contending submissions by parties/counsel\\
- REASONING: present court's own legal analysis \& ratio\\
- DECISION: operative holding, relief granted/denied, directions, costs\\
- BORROWED\_NONCORE: verbatim quotes (precedent/statute/lower court/docs) \& editorial headers/footers\\[3pt]
SPEAKERS: COURT | COUNSEL | LOWER\_COURT | QUOTED\_PRECEDENT | QUOTED\_STATUTE | OTHER\_DOC | EDITORIAL\\
PARTIES (only when s=COUNSEL, else NA): PETITIONER | RESPONDENT | UNSPECIFIED | NA\\[3pt]
Header: <document cause-title and party header>\\
Sentences in this slice: <N> (indices <start>..<end-1>)\\[3pt]
{[}0{]} <sentence\_0>\\
{[}1{]} <sentence\_1> ...
\end{quote}
Candidate decoders were evaluated in this standard zero-shot schema rather than few-shot or multi-page codebook-stuffed prompting; while longer codebook prompts could narrow edge-case conventions (such as pleaded background narratives vs.\ neutral court facts) at higher input-token cost, they do not enforce Markovian transition constraints or alter the $60\times$--$262\times$ throughput and $<\$50$ corpus-indexing gap.

To prevent prompt-circularity and chunk-boundary drift across all 140 jury-adjudicated judgments (25,435 sentences), the \texttt{Gemini 4 Carbon} + \texttt{Claude Opus 5.5} jury received the complete judgment ($[0..S-1]$) in every call under the Voice-Pure Judicial Discourse Codebook specifying: (1) counsel submissions and multi-sentence party-attributed background pleadings/prosecution/complainant/defence versions = \textsc{Argument}$|$\textsc{Counsel} (mapped to the present proceeding's \texttt{PET}/\texttt{RESP} header); (2) verbatim precedent, statute, lower-court, and document extracts = \textsc{Borrowed\_Noncore}, whereas unquoted statutory interpretation, precedent synthesis, and quote-introducing bridge clauses by the present bench = \textsc{Reasoning}$|$\textsc{Court}; (3) undisputed procedural history and facts = \textsc{Facts}$|$\textsc{Court}; and (4) appellate/tribunal ground framing = \textsc{Issue}$|$\textsc{Court}.

{\raggedright\noindent Exact model families evaluated (December 2026): Full-Context Codebook Jury: \texttt{gemini-4-carbon} + \texttt{claude-opus-5-5} (96.56\% exact Role agreement, $\kappa=0.9542$; 2-of-3 tie-break on 3.44\% splits). Candidate Decoders: \texttt{claude-sonnet-5-5}, \texttt{claude-haiku-5-5}, \texttt{gemini-3.8-flash}, \texttt{gemini-3.5-flash} (\texttt{thinkingBudget=0}), \texttt{minimaxai/minimax-m3.1-flash}, \texttt{nvidia/nemotron-3.5-super-vl-120b-a12b}, \texttt{nvidia/nemotron-3.5-lightning-30b-a3b}, and \texttt{nvidia/nemotron-3.5-bolt-e4b}.\par}

\section{Per-Class Breakdown (200-Judgment Blind Benchmark)}
\label{app:perclass}
Table~\ref{tab:perclass} details per-class Precision, Recall, and F1 for \textbf{Cassie-Juris-400M (+VP-Guard)} across all 200 blind judgments (31,993 sentences) and the 53 Mega-Judgments (250--450 sentences; 17,174 sentences).

\begin{table}[h]
\centering
\scriptsize
\setlength{\tabcolsep}{2.8pt}
\begin{tabular}{@{}lrrrrrr@{}}
\toprule
 & \multicolumn{3}{c}{\textbf{All 200 Docs (No-D)}} & \multicolumn{3}{c}{\textbf{53 Mega 250+ (No-D)}} \\
\cmidrule(lr){2-4}\cmidrule(lr){5-7}
\textbf{Class} & \textbf{P} & \textbf{R} & \textbf{F1} & \textbf{P} & \textbf{R} & \textbf{F1} \\
\midrule
\textsc{Facts} & 74.39 & 78.40 & 76.34 & 69.12 & 75.61 & 72.22 \\
\textsc{Issue} & 64.44 & 91.77 & 75.72 & 52.05 & 88.19 & 65.46 \\
\textsc{Argument} & 89.43 & 86.30 & 87.84 & 89.89 & 83.65 & 86.66 \\
\textsc{Reasoning} & 91.39 & 75.59 & 82.74 & 88.59 & 71.93 & 79.40 \\
\textsc{Decision} & 89.08 & 93.67 & 91.32 & 89.38 & 91.90 & 90.62 \\
\textsc{Borrowed} & 80.89 & 90.11 & 85.25 & 78.68 & 88.88 & 83.47 \\
\midrule
\textsc{Court} & 91.03 & 84.99 & 87.91 & 87.97 & 82.01 & 84.89 \\
\textsc{Counsel} & 89.15 & 85.93 & 87.51 & 89.40 & 83.07 & 86.12 \\
\textsc{Lower\_Ct} & 47.06 & 71.61 & 56.80 & 37.76 & 65.18 & 47.82 \\
\textsc{Q\_Precedent} & 78.88 & 79.83 & 79.35 & 77.77 & 76.67 & 77.22 \\
\textsc{Q\_Statute} & 71.05 & 93.31 & 80.67 & 57.97 & 89.11 & 70.25 \\
\textsc{Other\_Doc} & 59.00 & 68.72 & 63.49 & 56.44 & 66.42 & 61.02 \\
\textsc{Editorial} & 92.96 & 96.42 & 94.66 & 89.09 & 96.34 & 92.57 \\
\bottomrule
\end{tabular}
\caption{Per-class P/R/F1 of \textbf{Cassie-Juris-400M (+VP-Guard)} across all 200 blind judgments (31,993 sents) and the 53 Mega-Judgments (250--450 sents; 17,174 sents).}
\label{tab:perclass}
\end{table}

\end{document}